\documentclass[conference]{IEEEtran}

\usepackage{amsmath,amssymb}
\usepackage{graphicx}
\usepackage{booktabs}
\usepackage{array}
\usepackage{multirow}
\usepackage{algorithm}
\usepackage{algorithmic}
\usepackage{cite}
\usepackage{url}
\usepackage{xcolor}
\usepackage{listings}
\usepackage{balance}

\graphicspath{{figures/}}
\title{From Macro to Micro: Intent-Aware\\Micro-Assessment Generation}

\author{
\IEEEauthorblockN{Aashish Pandey}
\IEEEauthorblockA{University of North Texas\\
\texttt{aashishpandey2@my.unt.edu}}
\and
\IEEEauthorblockN{Ram Dantu}
\IEEEauthorblockA{University of North Texas\\
\texttt{Ram.Dantu@unt.edu}}
}

\begin{document}
\maketitle

\begin{abstract}
Complex assessment questions bundle several skills, making feedback coarse and instructional gaps difficult to locate. We formulate decomposition as selective, fixed cardinality set control: a generator proposes an exact size set, interpretable signals identify failures in intent, coverage, atomicity, redundancy, and drift, and those signals govern acceptance, targeted revision, and best set selection without a unique gold decomposition. Applied to 400 university questions, the control layer accepts 79.25\% of sets without refinement and changes 202 of 1,200 final items. Among 83 score-flagged trajectories, best-observed selection is associated with atomicity rising from 0.62 to 0.81 and drift falling from 0.46 to 0.32. A matched no-feedback best-of-three control recovers the same intent and coverage means; feedback-guided selection has descriptively higher atomicity and lower redundancy, but the composite difference is not significant ($p=.061$). The method uses 1.30 generator and 9.60 documented total LLM invocations per source. Three method-blind human raters score final sets $4.2\pm0.29$ out of 5, and an independent blind LLM judge rates them 4.4. Post hoc labels reach 92\% Bloom and 89\% proficiency agreement with humans. The contribution is an inspectable quality assurance architecture for selective repair under weak supervision.
\end{abstract}


\section{Introduction}
University assessments often contain multiple skills, concepts, and reasoning steps within a single coarse prompt. While such assessments are useful for evaluating broad understanding, they are less effective for providing granular feedback, supporting curriculum alignment, or enabling adaptive evaluation, all of which are central to formative assessment and instructional feedback \cite{sadler1989,black1998,nicol2006,hattie2007}. This work studies micro-assessment generation from 400 university source questions. With three final micro-assessments generated per source, the output dataset contains 1,200 items. The goal is to preserve each source question's instructional intent while producing independently observable assessment units.

This task is more complex than paraphrasing or independent question generation because validity belongs to the set: its items must jointly cover the source while remaining atomic, nonrepetitive, and faithful. We therefore formulate micro-assessment decomposition as \emph{selective set control}. A generator proposes an exact-size set, and a structured scoring layer attributes failures to specific dimensions and governs revision, stopping, and best-set selection. The layer combines MiniLM signals with Llama-based concept extraction and rubric scoring; it is external to the generation step, not wholly external to the generator model family. The formulation builds on question generation \cite{du2017,akyon2021,craina2024,gatt2018} and iterative refinement \cite{madaan2023,shinn2023}, but makes the assessment set, rather than an individual response, the controlled object.

The contribution is a control architecture, not a new model: pedagogical requirements become an operational interface that makes failures observable and repairable. Most sets pass untouched; the architecture's value is to identify which do not, state the failing dimension, and revise only those. We therefore evaluate selectivity, repair behavior, and cost alongside mean quality, while separating in-loop signals from human and blind-model judgments.

The main contributions are:
\begin{enumerate}
  \item A selective, fixed-cardinality formulation in which the generated set is the unit of validation, targeted revision, stopping, and selection.
  \item Conditional repair evidence separating alignment recovered by resampling from descriptive atomicity and redundancy gains under feedback-guided selection, at 0.30 additional generator invocations per source overall.
  \item A layered evaluation separating in-loop proxies from method-blind human ratings, blind LLM judgment, and post hoc label validation.
\end{enumerate}

\section{Related Work}
Automatic question generation has a long history in educational NLP, ranging from rule-based and ranking-based question construction \cite{heilman2010} to neural question generation for reading comprehension \cite{du2017}. More recent work studies LLM-based educational question generation and Bloom-level control \cite{craina2024}, while domain-specific generation studies show the value of adapting question generation to particular instructional contexts \cite{akyon2021}. The broader natural language generation literature also emphasizes that generation quality depends on both task design and evaluation methodology, with traditional reference-based metrics such as BLEU and ROUGE often serving as useful but incomplete comparison points \cite{gatt2018,celikyilmaz2020,papineni2002,lin2004}. The present work differs by treating the output as a fixed-cardinality set of micro-assessments rather than as independent generated questions.

Iterative refinement has become a useful paradigm for improving LLM outputs without full model retraining. Madaan et al. \cite{madaan2023} alternate between feedback and revision steps to improve generation quality across multiple tasks. Shinn et al. \cite{shinn2023} similarly use verbal feedback signals to improve downstream behavior through textual reflection rather than weight updates. The present work is aligned with that family of methods, but differs in two ways: refinement is explicitly set constrained, and the feedback signal is grounded in pedagogical decomposition criteria rather than generic task success.

Question decomposition has also been studied as a representation and prompting problem. In BREAK, Wolfson et al. \cite{wolfson2020} introduce Question Decomposition Meaning Representation, which represents the reasoning needed to answer a complex question as an ordered sequence of natural-language operations. BREAK targets question understanding and supplies reference decompositions for evaluating semantic parsing. Our objective is different: the generated units are not latent reasoning steps whose execution reconstructs an answer. They are standalone assessment items intended to measure separable parts of a source task. The framework consequently enforces a fixed output cardinality, evaluates the generated set for intent, coverage, atomicity, redundancy, and drift, and assigns Bloom and proficiency metadata after generation.

Khot et al. \cite{khot2023} decompose a problem during inference and route the resulting subtasks to modular, potentially specialized prompting handlers whose outputs are composed to solve the original task. The present framework instead produces the decomposition itself as the final educational artifact. It does not route subtasks to solver modules or combine intermediate answers. A generator creates exactly $K$ independently assessable questions, while a separate scoring layer supplies pedagogical feedback for the set and controls refinement and stopping.

Educationally, the work is grounded in the revised Bloom taxonomy \cite{anderson2001,krathwohl2002}, which provides a structured view of cognitive demand through Remember, Understand, Apply, Analyze, Evaluate, and Create. Bloom levels are used here as post hoc descriptors of generated micro-assessments rather than as hard generation labels. Cosine similarity operationalizes semantic alignment, coverage, and in-loop redundancy using modern sentence embeddings \cite{vaswani2017,devlin2019,cer2017,reimers2019,zhang2020}. Jaccard distance is used only for post hoc subskill-diversity analysis \cite{salton1983,jaccard1901}. These imperfect signals support refinement where gold decompositions are unavailable, consistent with weak-supervision approaches \cite{ratner2017}.

\section{Problem Definition}
Given a source assessment question $q$ and a target cardinality $K$, the goal is to generate a set of micro-assessments
\begin{equation}
Y=\{y_1,y_2,\ldots,y_K\}
\end{equation}
such that each item is atomic, the set collectively covers the source concepts, the generated items preserve instructional intent, redundancy is minimized, and semantic drift is controlled. Source difficulty is a prompt-level constraint evaluated separately after generation; it is not a sixth term in the composite score.

\subsection{Dataset}
The study uses 400 undergraduate computer science source-assessment questions collected from publicly available university course materials and other university-level sources. The questions span algorithms, cybersecurity, operating systems, computer networks, artificial intelligence, and other courses. Each source question is cleaned into a single prompt before decomposition; when course, topic, or Knowledge Unit metadata is available, it is retained as contextual information rather than as a gold label for generation quality. With target cardinality fixed at $K=3$, all 400 source questions produce 1,200 final micro-assessments. The emphasis on clear assessment items is consistent with established item-writing guidance \cite{haladyna2002}.

\section{System Architecture}
\begin{figure*}[t]
  \centering
  \includegraphics[width=0.90\textwidth]{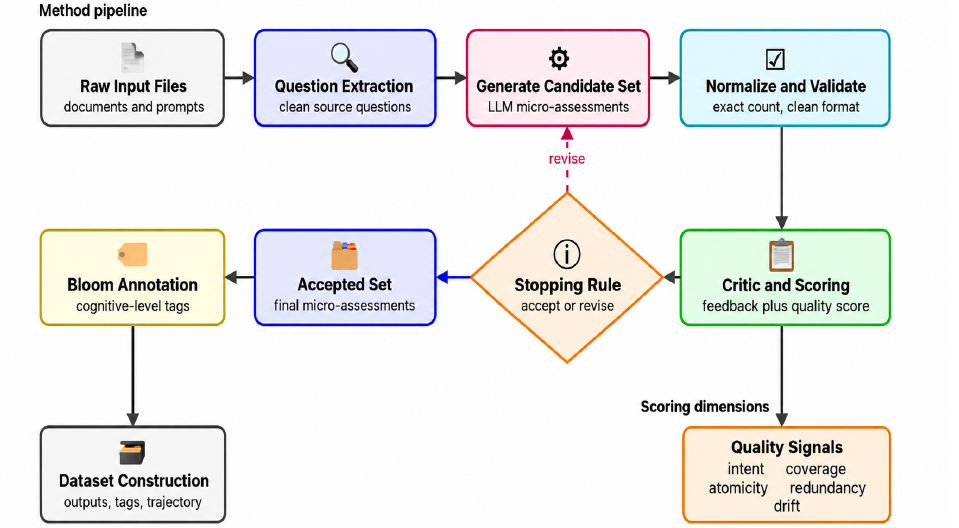}
  \caption{Proposed pipeline. Source questions are decomposed into fixed-cardinality sets, normalized, scored, refined until stopping, and stored with post hoc Bloom and proficiency labels.}
  \label{fig:pipeline}
\end{figure*}

The system in Fig.~\ref{fig:pipeline} uses Llama-3.1-70B-Instruct for generation, concept extraction, and rubric-based atomicity scoring, with MiniLM signals for the other four dimensions. Each cleaned question is paired with available course, topic, and outcome context. The generator $G$ produces $K$ candidates; normalization removes invalid or duplicate items and, if needed, backfills to exactly $K$.

The scoring layer uses all-MiniLM-L6-v2 to compute embedding-based signals for intent, coverage, redundancy, and drift; a rubric supplies atomicity feedback. These signals determine whether the set satisfies the stopping rule or requires refinement. After convergence, Bloom and proficiency labels are assigned as post hoc annotations rather than generation constraints.

\section{Method}
\subsection{Initial Set Generation and Normalization}
For each cleaned source question $q$, the generator produces $Y^{(1)}=G(q,K)$. The initial prompt supplies the human-assigned source-difficulty band, requires exactly three micro-assessments, and defines the five constraints of intent, coverage, atomicity, redundancy, and drift. The normalization operator removes malformed outputs, formatting artifacts, and duplicates while preserving valid items. If fewer than $K$ items remain, the generator regenerates or backfills only the missing items; validation repeats until the set contains exactly $K=3$ distinct micro-assessments.

For the evaluated full-method outputs, no set required regeneration or backfilling; normalization was limited to formatting cleanup and duplicate checking. The reported generator-invocation count includes initial generation and every subsequent refinement call through final-set selection.

\subsection{Scoring Feedback and Pedagogical Quality Signals}
At refinement round $t$, the scoring layer returns structured feedback $F^{(t)}=C(q,Y^{(t)})$ about missing coverage, unclear wording, intent loss, redundancy, and drift. The composite score is computed from proxy signals rather than learned from gold decomposition labels:
\begin{align}
\sigma^{(t)}={}&w_{\mathrm{int}}\operatorname{Intent}(q,Y^{(t)})
+w_{\mathrm{cov}}\operatorname{Coverage}(q,Y^{(t)})\nonumber\\
&+w_{\mathrm{atom}}\operatorname{Atomicity}(Y^{(t)})
-w_{\mathrm{red}}\operatorname{Redundancy}(Y^{(t)})\nonumber\\
&-w_{\mathrm{drift}}\operatorname{Drift}(q,Y^{(t)}).
\label{eq:score}
\end{align}
The fixed weights are
\begin{align}
w_{\mathrm{int}}&=0.50,\quad w_{\mathrm{cov}}=0.30,\quad w_{\mathrm{atom}}=0.10,\nonumber\\
w_{\mathrm{red}}&=0.05,\quad w_{\mathrm{drift}}=0.05.
\end{align}
These design weights were fixed after manual inspection of score behavior on 50 disjoint development questions; they were not fitted against human or blind-judge outcomes. They encode a face-valid priority ordering: intent first, coverage second, atomicity third, and smaller redundancy and drift penalties. No formal weight optimization or Pareto front was estimated.

\subsubsection{Intent preservation}
\begin{align}
\operatorname{Intent}(q,Y)&=\cos(e(q),\operatorname{Agg}(Y)),\nonumber\\
\operatorname{Agg}(Y)&=\frac{1}{K}\sum_{i=1}^{K}e(y_i).
\end{align}

\subsubsection{Coverage}
Let $C(q)=\{c_1,\ldots,c_M\}$ denote the concept units extracted from the source prompt. Then
\begin{equation}
\operatorname{Coverage}(q,Y)=\frac{1}{M}\sum_{m=1}^{M}\max_{y\in Y}\cos(e(c_m),e(y)).
\end{equation}
The extracted list is fixed across all scoring and refinement rounds.

\subsubsection{Atomicity}
\begin{equation}
\operatorname{Atomicity}(Y)=\frac{1}{K}\sum_{i=1}^{K}a(y_i),
\end{equation}
where $a(y_i)\in\{0,0.5,1\}$ is assigned by Llama-3.1-70B-Instruct using a fixed rubric: 1 denotes one primary skill with one observable response, 0.5 denotes closely related but separable tasks, and 0 denotes multiple independent skills or deliverables.

\subsubsection{Redundancy}
\begin{equation}
\operatorname{Redundancy}(Y)=\frac{2}{K(K-1)}\sum_{1\leq i<j\leq K}\cos(e(y_i),e(y_j)).
\end{equation}
This embedding-based redundancy signal is used in every reported generation run; the subskill Jaccard distance reported later is a separate post hoc diversity analysis.

\subsubsection{Drift}
\begin{equation}
\operatorname{Drift}(q,Y)=\frac{1}{K}\sum_{i=1}^{K}\left[1-\cos(e(q),e(y_i))\right].
\end{equation}
Cosine values are used unchanged rather than clipped at zero. Intent and drift are related source-alignment summaries rather than independent dimensions; coverage remains the separate concept-to-item support measure.

\subsection{Refinement Update and Stopping}
If the current set does not satisfy the stopping rule, the refinement prompt provides the source question, current three-item decomposition, and feedback for all five constraints. The generator revises the existing set, after which normalization restores exactly $K$ valid items. Generation stops when any one of the following conditions holds:
\begin{equation}
\sigma^{(t)}\geq\tau\quad\lor\quad
\left(t>1\land\left|\sigma^{(t)}-\sigma^{(t-1)}\right|<\epsilon\right)
\quad\lor\quad t=T.
\end{equation}
In the experiments, $\tau=0.80$, $\epsilon=0.01$, and $T=3$. Initial generation is $t=1$ and counts toward the budget. The best observed set is returned.

\subsection{Post Hoc Bloom Annotation and Dataset Construction}
The highest-scoring observed set is accepted as $Y^*$. Llama-3.1-70B-Instruct then performs post hoc annotation through separate classification prompts. Bloom labels use the six revised Bloom categories; proficiency labels use Beginner, Intermediate, and Advanced. These annotations follow final-set selection and do not affect generation, scoring, refinement, or stopping.

\section{Main Decomposition Algorithm}
\begin{algorithm}[t]
\caption{Selective Set-Controlled Micro-Assessment Decomposition}
\label{alg:main}
\begin{algorithmic}[1]
\REQUIRE Raw files $\mathcal{F}$; generator $G$; concept extractor $X$; scoring function $S$; stopping rule $\mathrm{STOP}(\cdot)$; target count $K$; maximum rounds $T$
\ENSURE Dataset $\mathcal{D}$ containing refined sets, post hoc annotations, and trajectories
\STATE $Q\leftarrow\mathrm{ExtractQuestions}(\mathcal{F})$
\STATE $\mathcal{D}\leftarrow\emptyset$
\FORALL{$q\in Q$}
  \STATE $L_q\leftarrow X(q)$
  \STATE $Y^{(1)}\leftarrow G(q,K)$
  \STATE $Y^{(1)}\leftarrow\mathrm{NormalizeAndValidate}(Y^{(1)},K)$
  \STATE $\mathcal{T}_q\leftarrow\emptyset$, $\sigma_{\mathrm{best}}\leftarrow-\infty$, $Y_{\mathrm{best}}\leftarrow Y^{(1)}$
  \FOR{$t=1$ to $T$}
    \STATE $F^{(t)}\leftarrow C(q,L_q,Y^{(t)})$
    \STATE $\sigma^{(t)}\leftarrow S(q,Y^{(t)},F^{(t)})$
    \STATE append $(t,Y^{(t)},F^{(t)},\sigma^{(t)})$ to $\mathcal{T}_q$
    \IF{$\sigma^{(t)}>\sigma_{\mathrm{best}}$}
      \STATE $\sigma_{\mathrm{best}}\leftarrow\sigma^{(t)}$, $Y_{\mathrm{best}}\leftarrow Y^{(t)}$
    \ENDIF
    \IF{$\mathrm{STOP}(F^{(t)},\sigma^{(t)},Y^{(t)},t)$}
      \STATE \textbf{break}
    \ENDIF
    \STATE $Y^{(t+1)}\leftarrow G(q,Y^{(t)},F^{(t)},K)$
    \STATE $Y^{(t+1)}\leftarrow\mathrm{NormalizeAndValidate}(Y^{(t+1)},K)$
  \ENDFOR
  \STATE $Y^*\leftarrow Y_{\mathrm{best}}$
  \STATE assign post hoc Bloom and proficiency labels to each $y\in Y^*$
  \STATE add $(q,Y^*,\mathcal{T}_q)$ and annotations to $\mathcal{D}$
\ENDFOR
\RETURN $\mathcal{D}$
\end{algorithmic}
\end{algorithm}

\section{Experimental Setup and Evaluation}
The primary automated evaluation uses the same 400 sources and 1,200 generated items for every automated method. Human reviewers assign each source to one of three difficulty bands using a fixed rubric. Basic questions require recall, direct explanation, or application of one familiar concept with minimal reasoning. Intermediate questions require connecting multiple concepts, completing several reasoning steps, or applying knowledge in a moderately unfamiliar situation. Advanced questions require substantial analysis, design, evaluation, synthesis, or solution of a complex and unfamiliar problem. Difficulty preservation is examined on 150 items, 50 per band. The human comparison uses 400 matched source-level sets for each of six automated methods. The expert comparison uses 400 matched sources, and BREAK validation uses 100 held-out questions.

\subsection{Evaluation Without Gold Decomposition Labels}
This task does not assume a single gold decomposition for each source assessment. A broad computer science question can often be decomposed into several valid micro-assessment sets, depending on instructor emphasis, target granularity, and expected proficiency level. The evaluation therefore asks whether each generated set satisfies pedagogical constraints required for useful decomposition. These are proxy measurements rather than ground truth.

\subsection{Implementation Details}
All generated micro-assessment sets are produced with Llama-3.1-70B-Instruct \cite{grattafiori2024}. The embedding-based scoring layer uses all-MiniLM-L6-v2, based on compact transformer distillation ideas from MiniLM \cite{wang2020}. The same embedding model is used across the proposed method and automatic baselines so comparisons differ by refinement strategy rather than evaluation model.

\begin{table*}[t]
\caption{Experimental settings used for generation, refinement, scoring, and human evaluation.}
\label{tab:settings}
\centering\footnotesize
\begin{tabular}{p{0.23\textwidth}p{0.69\textwidth}}
\toprule
Setting & Value\\
\midrule
Source dataset & 400 undergraduate CS source questions\\
Development subset & 50 stratified questions, disjoint from evaluation\\
Final generated dataset & 1,200 micro-assessments ($K=3$ per source)\\
Generator model & Llama-3.1-70B-Instruct\\
Post hoc label assigner & Llama-3.1-70B-Instruct with category definitions\\
Independent blind judge & GPT-5.4 (\texttt{gpt-5.4-2026-03-05})\\
Scoring models & all-MiniLM-L6-v2; Llama for concepts and atomicity\\
Target output size & Instructor-specified $K$; $K=3$\\
Decoding temperature & 0.3\\
Similarity metric & Cosine similarity\\
Cardinality control & Deduplicate and regenerate/backfill to exactly $K$ items\\
Scoring terms & Intent, coverage, atomicity, redundancy, drift\\
Scoring weights & 0.50, 0.30, 0.10, 0.05, 0.05\\
Quality threshold & $\tau=0.80$ on composite score $\sigma^{(t)}$\\
Change tolerance & $\epsilon=0.01$\\
Maximum rounds & $T=3$, including initial generation at $t=1$\\
Output selection & Highest-scoring observed set\\
Baseline control & Same sources, $K$, models, and metrics\\
Difficulty analysis sample & 150 generated micro-assessments, 50 per source difficulty band\\
Human evaluation sample & 400 matched source-level sets per method\\
Human comparison methods & Six automated methods\\
Human raters & 3 PhD computer science teaching assistants\\
Rating scale & 1--5 Likert scale\\
Agreement metric & Krippendorff's $\alpha$ with ordinal distance\\
\bottomrule
\end{tabular}
\end{table*}

\begin{table*}[t]
\caption{Prompt specifications used at each stage.}
\label{tab:prompts}
\centering\scriptsize
\begin{tabular}{p{0.16\textwidth}p{0.31\textwidth}p{0.45\textwidth}}
\toprule
Stage & Input & Required behavior and output\\
\midrule
Initial generation & Source question and human-assigned difficulty band & Produce exactly three micro-assessments satisfying intent, coverage, atomicity, redundancy, and drift constraints.\\
Refinement & Source question, current three-item set, and five-dimension feedback & Revise deficient items while preserving valid content and return exactly three items.\\
Bloom annotation & Final item and definitions of all six Bloom categories & Assign exactly one of Remember, Understand, Apply, Analyze, Evaluate, or Create.\\
Proficiency annotation & Final item and definitions based on knowledge, reasoning depth, complexity, and cognitive effort & Assign exactly one of Beginner, Intermediate, or Advanced.\\
Blind evaluation & Source question and anonymous, randomly ordered method outputs & Return five diagnostic ratings plus an overall pedagogical usefulness rating, each on a five-point scale.\\
\bottomrule
\end{tabular}
\end{table*}

\subsection{Human Evaluation Protocol}
Three PhD computer science teaching assistants worked independently with method identities hidden. Each judged overall quality for 2,800 sets and six additional criteria for the 400 proposed-method sets, totaling 5,200 decisions. Ten evaluation-pool sets served as independent rubric familiarization without discussion or rescoring. Ratings use a five-point Likert scale, and agreement is measured using Krippendorff's $\alpha$ with an ordinal distance function \cite{krippendorff2018}. The evaluation is designed as a method-blind validity check. Raters judge whether outputs preserve source intent, cover relevant concepts, avoid repetition, remain appropriately granular, and support feedback or practice rather than matching a single gold decomposition.

\begin{table}[t]
\caption{Criterion-level human evaluation rubric.}
\label{tab:rubric}
\centering\scriptsize
\begin{tabular}{p{0.24\columnwidth}p{0.56\columnwidth}c}
\toprule
Criterion & Rater question & Scale\\
\midrule
Instructional faithfulness & Does the generated set preserve the instructional goal of the original question? & 1--5\\
Completeness & Does the set capture the major concepts and requirements? & 1--5\\
Independent assessability & Is each item focused on one clear, independently assessable skill? & 1--5\\
Non-repetition & Do the items avoid unnecessary repetition or near-duplicate prompts? & 1--5\\
Difficulty preservation & Does the generated set preserve the expected undergraduate difficulty level? & 1--5\\
Overall pedagogical usefulness & Would the set support feedback, diagnosis, or targeted practice? & 1--5\\
\bottomrule
\end{tabular}
\end{table}

\begin{table}[t]
\caption{Criterion-level human ratings for the proposed method.}
\label{tab:human}
\centering\scriptsize
\begin{tabular}{lccc}
\toprule
Criterion & Mean & Std. & Ordinal $\alpha$\\
\midrule
Instructional faithfulness & 4.0 & 0.30 & 0.84\\
Completeness & 4.2 & 0.32 & 0.83\\
Independent assessability & 3.9 & 0.25 & 0.86\\
Non-repetition & 4.3 & 0.38 & 0.78\\
Difficulty preservation & 4.7 & 0.40 & 0.88\\
Overall pedagogical usefulness & 4.3 & 0.20 & 0.83\\
Overall quality & 4.2 & 0.29 & 0.89\\
\bottomrule
\end{tabular}
\end{table}

Instructional faithfulness, completeness, non-repetition, difficulty preservation, and overall pedagogical usefulness receive means of at least 4.0. Independent assessability has the lowest criterion mean, although its rating remains favorable at 3.9. Among automated methods, the proposed method has the highest mean human overall rating (4.2), followed by ontology-guided generation (4.05), enhanced prompting and self-refinement (4.0), rubric refinement (3.9), and one-pass generation (3.5). The same raters score all 400 expert-authored references at $4.5\pm0.20$, with ordinal $\alpha=.82$.

The same three raters independently labeled all 1,200 final micro-assessments with the supplied Bloom and proficiency definitions. Generator labels match the human labels for 92\% of Bloom assignments and 89\% of proficiency assignments. Agreement among human labels is $\alpha=.93$ for Bloom and $\alpha=.90$ for proficiency.

\subsection{Baseline Methods}
We include a one-pass LLM, a same-model self-refinement approach, and three controlled baselines. The enhanced-prompt baseline receives the target cardinality and definitions of all five criteria but no loop informed by scores. The rubric-refinement baseline uses two generator invocations: initial generation followed by one combined critique-and-revision call using the written rubric, without embedding scores, the weighted composite, or score-informed stopping. The ontology-guided baseline receives retrieved course topic, Knowledge Unit, or concept descriptions and produces three items without the proposed scoring loop. Decompositions written by instructors are evaluated as an expert reference.

\begin{figure*}[t]
  \centering
  \includegraphics[width=0.88\textwidth]{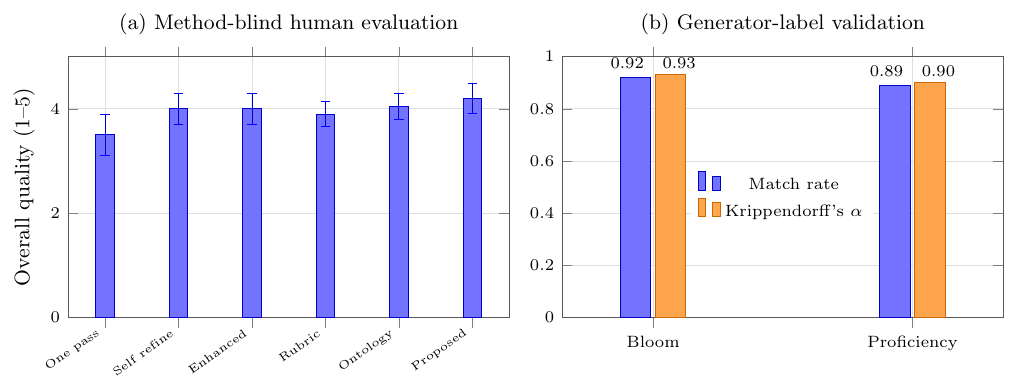}
  \caption{Independent evaluation results. (a) Overall ratings for all six automated methods; bars show means and SDs across 400 per-set ratings after averaging the three raters. (b) Human validation of generator-assigned labels over all 1,200 final items.}
  \label{fig:independent}
\end{figure*}

\subsection{Independent Blind LLM Evaluation}
To reduce dependence on the embedding signals used during refinement, the pinned GPT-5.4 snapshot \texttt{gpt-5.4-2026-03-05} serves as an independent blind judge. This model is separate from the Llama-3.1-70B-Instruct generator and all-MiniLM-L6-v2 scoring model. Each automated method and the expert reference are judged on 400 matched sources. Outputs receive anonymous identifiers and randomized order; method names, automatic metrics, histories, and labels are withheld.

The judge provides five diagnostic ratings and an overall pedagogical usefulness rating with justification. Each criterion is first averaged over the 400 sources; the reported blind entry is the unweighted mean of those six criterion means. Source-level dispersion cannot be recovered from the retained aggregates, so no blind-judge SD or standard error is reported.

\begin{table*}[t]
\caption{Comparison across 400 matched sources. Automatic entries report source-level mean $\pm$ SD.}
\label{tab:comparison}
\centering\scriptsize
\begin{tabular}{lccccccc}
\toprule
Method & Intent & Coverage & Atomicity & Redundancy & Drift & Blind judge (1--5) & Max gen./source\\
\midrule
One-pass LLM & $0.72\pm0.28$ & $0.70\pm0.31$ & $0.70\pm0.24$ & $0.25\pm0.16$ & $0.39\pm0.19$ & 3.4 & 1\\
Same-model self-refinement & $0.75\pm0.28$ & $0.72\pm0.30$ & $0.76\pm0.21$ & $0.20\pm0.14$ & $0.31\pm0.23$ & 3.7 & 3\\
Enhanced prompt & $0.73\pm0.25$ & $0.75\pm0.24$ & $0.84\pm0.20$ & $0.24\pm0.19$ & $0.29\pm0.22$ & 3.9 & 1\\
Rubric-based refinement & $0.73\pm0.27$ & $0.77\pm0.22$ & $0.86\pm0.27$ & $0.20\pm0.27$ & $0.30\pm0.25$ & 3.9 & 2\\
Ontology guided & $0.78\pm0.24$ & $0.75\pm0.26$ & $0.88\pm0.20$ & $0.17\pm0.29$ & $0.25\pm0.22$ & 4.0 & 1\\
Expert-authored reference & $0.90\pm0.15$ & $0.93\pm0.14$ & $0.93\pm0.10$ & $0.05\pm0.08$ & $0.12\pm0.13$ & 4.6 & N/A\\
Proposed method & $0.82\pm0.20$ & $0.92\pm0.22$ & $0.93\pm0.18$ & $0.10\pm0.13$ & $0.21\pm0.16$ & 4.4 & 3\\
\bottomrule
\end{tabular}
\end{table*}

Documented execution units give 520 generator, 400 concept-extraction, and 520 atomicity calls: 1,440 control-stage LLM invocations (3.60/source). The 2,400 item-level annotation calls yield 3,840 total (9.60/source), while four MiniLM signals per scoring round add 2,080 embedding computations. Tokens, latency, energy, and monetary cost were not retained; 1.30 therefore describes generator use only, not end-to-end efficiency.

\begin{table}[t]
\caption{Lower-tail reliability across 400 sources per automated method.}
\label{tab:lower-tail}
\centering\scriptsize
\begin{tabular}{lccc}
\toprule
Method & 10th percentile & Worst score & Atomicity $<.70$\\
\midrule
One pass & 0.37 & 0.26 & 55\\
Self refinement & 0.39 & 0.30 & 53\\
Enhanced prompt & 0.44 & 0.34 & 48\\
Rubric refinement & 0.42 & 0.32 & 49\\
Ontology guided & 0.43 & 0.33 & 49\\
Proposed method & 0.49 & 0.31 & 37\\
\bottomrule
\end{tabular}
\end{table}

\subsection{Component Ablation and Statistical Tests}
All ablations use the same 400 sources, base generator, decoding parameters, and target cardinality. They are independent stochastic runs rather than paired transformations of full-method outputs. The normalization-constraint condition intentionally also changes the prompt by removing exact-cardinality and distinctness requirements, as well as postprocessing validation; it is therefore a constraint ablation, not an isolated ablation of normalization.

\begin{table}[t]
\caption{Descriptive component ablation on 400 matched source questions.}
\label{tab:ablation}
\centering\scriptsize
\begin{tabular}{lccccc}
\toprule
Configuration & Intent & Cov. & Atom. & Red. & Drift\\
\midrule
Full method & 0.82 & 0.92 & 0.93 & 0.10 & 0.21\\
Without normalization constraints & 0.74 & 0.76 & 0.85 & 0.24 & 0.29\\
Without embedding feedback & 0.73 & 0.76 & 0.83 & 0.25 & 0.31\\
Without composite scoring & 0.74 & 0.77 & 0.82 & 0.30 & 0.32\\
Without source-aware stopping & 0.80 & 0.82 & 0.84 & 0.15 & 0.28\\
\bottomrule
\end{tabular}
\end{table}

\begin{table}[t]
\caption{Operational sensitivity over independent stochastic runs.}
\label{tab:sensitivity}
\centering\scriptsize
\begin{tabular}{lcc}
\toprule
Setting & Refined sets & Gen./source\\
\midrule
$\tau=0.75$ & 56 & 1.22\\
$\tau=0.80$ (default) & 83 & 1.30\\
$\tau=0.85$ & 118 & 1.45\\
Coverage focused $(.35,.45,.10,.05,.05)$ & 92 & 1.38\\
Intent focused $(.55,.25,.10,.05,.05)$ & 68 & 1.28\\
\bottomrule
\end{tabular}
\end{table}

The full proxy correlation matrix confirms very strong inverse dependence between intent and drift ($\rho=-.82$), as expected from their definitions. Intent and coverage are strongly associated ($\rho=.51$), whereas all remaining absolute correlations are at most .35. The 0.55 combined Intent--Drift weight gives semantic source proximity disproportionate influence; this dependence is treated as a design limitation rather than evidence for two independent constraints.

\subsection{External Structural Validation on BREAK}
To examine whether the structural refinement behavior transfers beyond the university-assessment dataset, we apply the unchanged framework to 100 randomly sampled questions from the reserved BREAK QDMR test split \cite{wolfson2020}. The generator, embedding model, target cardinality, five scoring dimensions, weights, and stopping values are reused without retuning. Single-pass generation and self-refinement with the same model are evaluated on the same questions.

\begin{figure*}[t]
  \centering
  \includegraphics[width=0.90\textwidth]{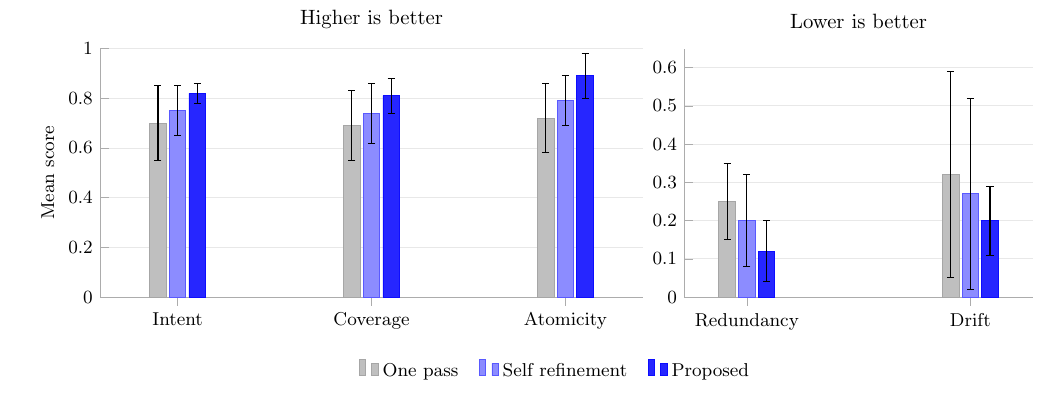}
  \caption{External structural validation on 100 randomly sampled questions from the reserved BREAK QDMR test split. Bars show means and error bars show standard deviations across matched questions. Higher values are preferred for intent, coverage, and atomicity; lower values are preferred for redundancy and drift.}
  \label{fig:break}
\end{figure*}

The proposed method records higher intent, coverage, and atomicity and lower redundancy and drift than both comparison methods. These results provide evidence that the structural constraints transfer to an external question-decomposition dataset, while not establishing transfer of the framework's educational annotations or downstream learning effects.

\section{Results and Analysis}
\subsection{Aggregate Bloom and Proficiency Profiles}
The 1,200-item Bloom distribution contains 275 Remember, 253 Understand, 211 Apply, 317 Analyze, 79 Evaluate, and 65 Create labels. The proficiency distribution contains 525 Beginner, 568 Intermediate, and 107 Advanced items. The labels are descriptive rather than evidence that one proficiency mix is universally preferable.

\subsection{Aggregate Quality, Gate, and Pipeline Behavior}
After proficiency assignment, let $S_i$ denote the subskill set associated with micro-assessment $y_i$. Pairwise subskill Jaccard distance is
\begin{equation}
d_J(S_i,S_j)=1-\frac{|S_i\cap S_j|}{|S_i\cup S_j|},
\end{equation}
and the set value is
\begin{align}
\operatorname{PairwiseJaccard}(Y)&=\frac{2}{K(K-1)}\sum_{1\leq i<j\leq K}d_J(S_i,S_j),\nonumber\\
K&=3.
\end{align}
The average pairwise subskill Jaccard distance is approximately 0.85. Average final semantic alignment is approximately 0.82, matching the intent mean in Table~\ref{tab:comparison}.

Let $r_i=1$ when an accepted micro-assessment differs from its initial version and $r_i=0$ otherwise. If $N_{\mathrm{micro}}$ is the number of generated micro-assessments, then
\begin{equation}
\operatorname{ItemChangeRate}=\frac{1}{N_{\mathrm{micro}}}\sum_{i=1}^{N_{\mathrm{micro}}}r_i.
\end{equation}
Of 400 initial sets, 317 meet $\tau$, while 83 enter refinement. Of the 83 flagged trajectories, 21 subsequently reach $\tau$; the remaining 62 stop through the plateau criterion or generator-call limit. Among flagged trajectories, 70 yield selected changes and 13 retain their initial set. Seventy changed sets contain 202 of 210 items, so $202/1{,}200\approx0.168$ is an item change rate, not a set-refinement rate.

\begin{table*}[t]
\caption{Accepted-item change incidence and attributed parent-set proxy metrics.}
\label{tab:proficiency}
\centering\scriptsize
\begin{tabular}{lcccccccc}
\toprule
Proficiency & $n$ & Changed $n$ & Change rate & Intent & Coverage & Atomicity & Redundancy & Drift\\
\midrule
Beginner & 525 & 91 & 17.3\% & 0.81 & 0.95 & 0.95 & 0.12 & 0.22\\
Intermediate & 568 & 95 & 16.7\% & 0.82 & 0.90 & 0.91 & 0.08 & 0.20\\
Advanced & 107 & 16 & 15.0\% & 0.86 & 0.88 & 0.94 & 0.07 & 0.19\\
\bottomrule
\end{tabular}
\end{table*}

\begin{table*}[t]
\caption{Conditional repair analysis. Dashes indicate that set-level proxies are not assigned to individual change states.}
\label{tab:repair}
\centering\scriptsize
\begin{tabular}{lcccccc}
\toprule
Subset/state & $n$ & Intent & Coverage & Atomicity & Redundancy & Drift\\
\midrule
Accepted unchanged from initial set & 998 & -- & -- & -- & -- & --\\
Accepted after change & 202 & -- & -- & -- & -- & --\\
\multicolumn{7}{c}{\emph{Set-level repair analysis}}\\
Refined sets, initial state & 83 & 0.55 & 0.57 & 0.62 & 0.31 & 0.46\\
No-feedback best-of-three & 83 & 0.70 & 0.75 & 0.72 & 0.29 & 0.30\\
Refined sets, selected output & 83 & 0.70 & 0.75 & 0.81 & 0.20 & 0.32\\
\bottomrule
\end{tabular}
\end{table*}

Across the 83 flagged sets, the composite rises from 0.470 initially to 0.630 with feedback-guided selection; no-feedback best-of-three reaches 0.618. Both selected conditions have identical intent and coverage means (0.70, 0.75). Feedback-guided selection differs descriptively in atomicity (0.81 versus 0.72) and redundancy (0.20 versus 0.29), with similar drift (0.32 versus 0.30). The paired composite test is nonsignificant ($Z=2.00$, $p=.061$, $r=.220$; HL $=0.000$, 95\% CI $[-0.005,0.018]$). Component-level pairs were not retained, so those differences cannot be assigned statistical significance or a unique feedback effect.

\subsection{Difficulty Preservation Across Source Difficulty Bands}
\begin{table}[t]
\caption{Assigned proficiency within each human-assigned source difficulty band ($n=50$ per row).}
\label{tab:difficulty}
\centering\scriptsize
\begin{tabular}{lccc}
\toprule
Source band & Beginner & Intermediate & Advanced\\
\midrule
Basic & 80 & 12 & 8\\
Intermediate & 10 & 78 & 12\\
Advanced & 8 & 8 & 84\\
\bottomrule
\end{tabular}
\end{table}
Dominant-band Wilson 95\% intervals are $[0.67,0.89]$ for Basic, $[0.65,0.87]$ for Intermediate, and $[0.71,0.92]$ for Advanced. The distributions indicate broad difficulty awareness with limited neighboring-band variation, while the intervals appropriately qualify this 150-item analysis.

\section{Limitations}
The evidence establishes controlled generation behavior, not universal educational effectiveness. The computer science sources and limited BREAK check do not establish cross-disciplinary transfer or learning effects; those claims require deployment studies.

Evaluation independence is partial because proxies guide refinement. GPT-5.4 supports atomicity stability, but automatic scores remain proxies. Intent and drift are strongly dependent ($\rho=-.82$), so their 0.55 combined weight partially double-counts proximity. The expert anchor strengthens human evaluation, although tight SDs and unrecorded session timing may reflect workload or anchoring. Per-round histories, baseline and ablation pairs, source-level blind scores, and rater distributions remain unavailable; paired automatic tests, blind dispersion, and human histograms therefore remain incomplete. Future work should retain complete artifacts, vary judges, and measure learning outcomes.

\section{Conclusion}
This work frames micro-assessment decomposition as selective quality assurance. Its inspectable pipeline accepts 79.25\% of sets immediately, changes 202 of 1,200 items, and adds 0.30 generator invocations per source. In the flagged tail, resampling recovers alignment; feedback-guided selection retains it while showing descriptive atomicity and nonredundancy gains. Unavailable component-level pairs preclude a unique feedback attribution. The architecture detects and repairs decomposition failures without gold decompositions.

\section*{Acknowledgment}
We sincerely acknowledge and thank the National Centers of Academic Excellence in Cybersecurity, housed in the Division of Cybersecurity Education, Innovation and Outreach, at the National Security Agency (NSA), for partially supporting our research through Grant H98230-24-1-0113, and the CIO Office in the Department of War (DoW) through Grant HQ00342410081.

\balance

\clearpage

\appendices
\section{Full Reproducibility Prompt Templates}
This appendix reproduces the source-difficulty instructions, generation and refinement prompts, concept-extraction and atomicity rubrics, post hoc annotation prompts, blind-judge protocol, human-evaluation instructions, model settings, and output schemas used in the study. Placeholders enclosed in double braces are replaced with source-specific values at runtime.

\subsection{Concept-Extraction Prompt}
\begin{lstlisting}
SYSTEM MESSAGE
You extract distinct concepts and independently assessable requirements from a source assessment. Return valid JSON only. Do not generate questions or add requirements unsupported by the source.

USER MESSAGE
Source assessment:
{{SOURCE_QUESTION}}

Identify every distinct concept or assessable requirement needed to answer the source assessment. Merge overlapping requirements and remove duplicates. Use concise noun phrases that preserve technical specificity.

Return exactly this schema:
{
  "concepts": [
    "first distinct concept or requirement",
    "second distinct concept or requirement"
  ]
}
\end{lstlisting}

\subsection{Atomicity-Scoring Prompt}
\begin{lstlisting}
SYSTEM MESSAGE
You score whether each micro-assessment is independently assessable. Apply the same rubric to every item and return valid JSON only.

Rubric:
- 1.0: the item assesses one primary skill with one observable response.
- 0.5: the item contains closely related but separable tasks.
- 0.0: the item combines multiple independent skills or deliverables.

USER MESSAGE
Source assessment:
{{SOURCE_QUESTION}}

Complete micro-assessment set:
{{CURRENT_ITEMS}}

Score each item using the rubric. The set-level atomicity score is the arithmetic mean of the three item scores.
\end{lstlisting}

\subsection{Human Source-Difficulty Assignment Instructions}
\begin{lstlisting}
Assign each source assessment to exactly one difficulty band.

- Basic: recall, direct explanation, or application of one familiar concept with minimal reasoning.
- Intermediate: connecting multiple concepts, completing several reasoning steps, or applying knowledge in a moderately unfamiliar situation.
- Advanced: substantial analysis, design, evaluation, synthesis, or solution of a complex and unfamiliar problem.

Judge the knowledge and reasoning required, not sentence length or vocabulary. Record only Basic, Intermediate, or Advanced.
\end{lstlisting}

\subsection{Initial Generation Prompt}
\begin{lstlisting}
SYSTEM MESSAGE
You are an educational assessment designer. Decompose one university-level source assessment into exactly three independently assessable micro-assessments.

Requirements:
1. Preserve instructional intent.
2. Cover major concepts, requirements, and reasoning.
3. Make each item atomic.
4. Avoid redundancy.
5. Do not introduce unsupported concepts.
6. Preserve assigned difficulty.
7. Use standalone wording.
8. Return exactly three distinct items.

Do not provide answers, hints, solutions, Bloom labels, proficiency labels, scores, or introductory text. Return valid JSON only.

USER MESSAGE
Source assessment: {{SOURCE_QUESTION}}
Course or topic metadata: {{COURSE_TOPIC}}
Human-assigned source difficulty: {{SOURCE_DIFFICULTY}}
\end{lstlisting}

\subsection{Refinement Prompt}
\begin{lstlisting}
SYSTEM MESSAGE
You are refining an existing three-item micro-assessment set. Revise the set using supplied dimension-level feedback while preserving valid content. Return exactly three distinct, independently assessable items.

The revised set must preserve intent, cover all major requirements, make each item atomic, remove overlap, remove unsupported content, preserve difficulty, and contain exactly three standalone questions. Modify only what is necessary.

USER MESSAGE
Source assessment: {{SOURCE_QUESTION}}
Course or topic metadata: {{COURSE_TOPIC}}
Human-assigned source difficulty: {{SOURCE_DIFFICULTY}}
Current set: {{CURRENT_ITEMS}}

Automatic evaluation:
- Intent: {{INTENT_SCORE}}
- Coverage: {{COVERAGE_SCORE}}
- Atomicity: {{ATOMICITY_SCORE}}
- Redundancy: {{REDUNDANCY_SCORE}}
- Drift: {{DRIFT_SCORE}}
- Overall gate: {{OVERALL_SCORE}}

Required revisions: {{DIMENSION_LEVEL_FEEDBACK}}
\end{lstlisting}

\subsection{Bloom-Label Prompt}
\begin{lstlisting}
Assign exactly one revised Bloom category to each final micro-assessment.

Remember: retrieve or recognize factual knowledge.
Understand: explain, summarize, interpret, classify, or compare.
Apply: use a known procedure or principle in a familiar situation.
Analyze: break information into parts, examine relationships, or diagnose.
Evaluate: judge alternatives using explicit criteria or justify a decision.
Create: produce, design, formulate, or construct a new solution or artifact.

Classify the cognitive process required to answer the question, not merely the verb in its wording. Select the highest process necessary for a correct response. Return valid JSON only.
\end{lstlisting}

\subsection{Proficiency-Label Prompt}
\begin{lstlisting}
Assign exactly one proficiency category to each final micro-assessment.

Beginner: foundational terminology, direct recall, recognition, or one straightforward procedure with limited inference.
Intermediate: combining concepts, applying multistep procedures, interpreting conditions, or moderate reasoning.
Advanced: substantial abstraction, integration, evaluation, non-obvious reasoning, design, or complex constraints and edge cases.

Classify required subject knowledge, reasoning depth, problem complexity, and cognitive effort. Do not classify from sentence length, vocabulary difficulty, or surface wording alone.
\end{lstlisting}

\subsection{Blind-Judge Prompt}
\begin{lstlisting}
You are an independent evaluator of educational assessment decomposition. You receive one source assessment and one anonymous candidate set of exactly three micro-assessments. You are not told which method produced it. Evaluate only the supplied content.

Rate 1--5 for instructional faithfulness, completeness, independent assessability, non-repetition, difficulty preservation, and overall pedagogical usefulness. For non-repetition, a higher rating means less repetition. Judge completeness at the set level and independent assessability at both item and set levels. Do not use external tools or web access.
\end{lstlisting}

\subsection{Human-Evaluation Instructions}
\begin{lstlisting}
1. Read the source assessment and assigned difficulty.
2. Read all three candidate micro-assessments.
3. Give one overall-quality rating for every method.
4. For the proposed method, also rate each of the six criteria.
5. Do not discuss ratings before submission.
6. Judge only the supplied text.
7. Use the complete 1--5 scale.
8. Provide one concise, source-grounded justification.

Scale: 1 very poor; 2 poor; 3 adequate; 4 good; 5 excellent.
\end{lstlisting}

\onecolumn
\section{Proxy Correlation Matrix}
Table~\ref{tab:corr} reports the retained paired dependence analysis for the five final-set proxies. In the human protocol, the 10 familiarization sets came from the 400-source pool; their first ratings were retained, they were not rescored, and raters did not discuss them or receive consensus anchors. Session timing was not recorded, no attention or temporal-drift checks were used, and only aggregate and paired-test summaries remain.

\begin{table}[H]
\caption{Spearman correlations among final-set proxies for the proposed method ($n=400$).}
\label{tab:corr}
\centering\scriptsize
\begin{tabular}{lccccc}
\toprule
 & Intent & Coverage & Atomicity & Redundancy & Drift\\
\midrule
Intent & 1.00 & & & &\\
Coverage & 0.51 & 1.00 & & &\\
Atomicity & 0.26 & 0.21 & 1.00 & &\\
Redundancy & -0.24 & 0.05 & -0.21 & 1.00 &\\
Drift & -0.82 & -0.35 & -0.20 & 0.21 & 1.00\\
\bottomrule
\end{tabular}
\end{table}

\vspace{-0.75em}
\begin{table}[H]
\caption{Paired two-sided Wilcoxon tests on overall human quality across 400 matched source-level sets.}
\label{tab:wilcoxon}
\centering\scriptsize
\begin{tabular}{lcccccc}
\toprule
Proposed vs. & Nonzero & $Z$ & Raw $p$ & Holm $p$ & $|r|$ & HL shift [95\% CI]\\
\midrule
One pass & 322 & 7.20 & $<.001$ & $<.005$ & 0.360 & 0.667 [0.583, 0.750]\\
Self refinement & 243 & 3.45 & $<.001$ & $<.005$ & 0.173 & 0.167 [0.083, 0.250]\\
Enhanced prompt & 248 & 3.10 & .002 & $<.005$ & 0.155 & 0.167 [0.083, 0.250]\\
Rubric refinement & 261 & 4.10 & $<.001$ & $<.005$ & 0.205 & 0.333 [0.167, 0.417]\\
Ontology guided & 235 & 2.38 & .017 & .017 & 0.119 & 0.167 [0.083, 0.250]\\
Expert reference & 317 & -3.30 & .001 & -- & 0.165 & -0.200 [-0.490, -0.200]\\
\bottomrule
\end{tabular}
\end{table}

\end{document}